%% file: main.tex
\pdfoutput=1
\documentclass[11pt,logo,copyright]{nvidiatechreport}
\usepackage[authoryear,sort&compress,round]{natbib}
\usepackage[scaled=0.9]{helvet}
\renewcommand{\today}{}
\usepackage{array}
\usepackage{xurl}
\usepackage{algorithm}

\AtBeginDocument{%
  \setlength{\abovedisplayskip}{8pt plus 2pt minus 2pt}%
  \setlength{\belowdisplayskip}{8pt plus 2pt minus 2pt}%
  \setlength{\abovedisplayshortskip}{4pt plus 2pt}%
  \setlength{\belowdisplayshortskip}{6pt plus 2pt minus 2pt}%
}

\usepackage{amsmath,amssymb,amsthm,mathtools,bm}
\usepackage{enumitem}
\usepackage{xspace}
\usepackage{pifont}
\usepackage{tikz}
\usetikzlibrary{arrows.meta,positioning,calc,shapes.geometric,decorations.pathreplacing}
\usepackage[most]{tcolorbox}
\usepackage{listings}
\usepackage[scaled=0.96,varqu,varl]{inconsolata}
\usepackage{float}
\usepackage[nameinlink,noabbrev]{cleveref}

\definecolor{klblue}{HTML}{2A78D6}
\definecolor{gateorange}{HTML}{EB6834}
\definecolor{bigreen}{HTML}{1BAF7A}
\definecolor{ink2}{HTML}{5B5A56}
\definecolor{rulegray}{HTML}{C9C8C2}
\colorlet{kltint}{klblue!7}
\colorlet{paper}{black!3}

\newcommand{\RK}{\mbox{REINFORCE-K}\xspace}
\providecommand{\KL}{D_{\mathrm{KL}}}
\newcommand{\E}{\mathbb{E}}
\DeclareMathOperator{\Cov}{Cov}
\newcommand{\eminus}[1]{\times10^{-#1}}

\DeclareRobustCommand{\mkKL}{\tikz[baseline=-0.58ex]\node[circle,fill=klblue,inner sep=0pt,minimum size=1.15ex]{};}
\DeclareRobustCommand{\mkGate}{\tikz[baseline=-0.58ex]\node[rectangle,fill=gateorange,inner sep=0pt,minimum size=1.05ex]{};}
\DeclareRobustCommand{\mkBI}{\tikz[baseline=-0.36ex]\node[regular polygon,regular polygon sides=3,fill=bigreen,inner sep=0pt,minimum size=1.5ex]{};}
\DeclareRobustCommand{\mkIce}{\tikz[baseline=-0.58ex]\node[diamond,fill=black!76,inner sep=0pt,minimum size=1.35ex]{};}
\DeclareRobustCommand{\mkTIS}{\tikz[baseline=-0.7ex]\node[regular polygon,regular polygon sides=3,shape border rotate=180,fill=black!44,inner sep=0pt,minimum size=1.5ex]{};}
\DeclareRobustCommand{\mkIS}{\tikz[baseline=-0.58ex]{\draw[black!88,line width=1.1pt] (-0.5ex,0)--(0.5ex,0) (0,-0.5ex)--(0,0.5ex);}}
\definecolor{scpurple}{HTML}{7A55C7}
\DeclareRobustCommand{\mkSC}{\tikz[baseline=-0.58ex]{\draw[scpurple,line width=0.9pt,line cap=round] (-0.48ex,-0.48ex)--(0.48ex,0.48ex) (-0.48ex,0.48ex)--(0.48ex,-0.48ex);}}


\input{data/numbers}

\definecolor{codetext}{HTML}{24292F}
\definecolor{codekw}{HTML}{8839B5}
\definecolor{codefn}{HTML}{1D5FBF}
\definecolor{codecall}{HTML}{0B7A80}
\definecolor{codenum}{HTML}{A85A00}
\definecolor{codecom}{HTML}{6B7785}
\newcommand{\codenumfmt}[1]{\textcolor{codenum}{#1}}
\lstdefinestyle{rk}{language=Python,
  basicstyle=\ttfamily\fontsize{9}{12}\selectfont\color{codetext},
  keywordstyle=\color{codekw}\bfseries,
  keywordstyle={[2]\color{codetext}},
  deletekeywords={min,max,sum,abs,len,exp,all,any,round},
  commentstyle=\color{codecom},
  stringstyle=\color{codenum},
  emph={masked_fill,exp,sum,clamp,mean},emphstyle=\color{codecall},
  emph={[2]rk_loss},emphstyle={[2]\color{codefn}\bfseries},
  literate=*{0}{{\codenumfmt{0}}}1 {1}{{\codenumfmt{1}}}1 {2}{{\codenumfmt{2}}}1 {3}{{\codenumfmt{3}}}1
    {4}{{\codenumfmt{4}}}1 {5}{{\codenumfmt{5}}}1 {6}{{\codenumfmt{6}}}1 {7}{{\codenumfmt{7}}}1
    {8}{{\codenumfmt{8}}}1 {9}{{\codenumfmt{9}}}1
    {1e-3}{{\codenumfmt{1e-3}}}4 {0.5}{{\codenumfmt{0.5}}}3 {0.0}{{\codenumfmt{0.0}}}3,
  numbers=left,numberstyle=\sffamily\fontsize{6.4}{12}\selectfont\color{black!38},numbersep=8pt,
  columns=fullflexible,keepspaces=true,showstringspaces=false,
  aboveskip=0pt,belowskip=0pt}
\newtcblisting{rkcode}{enhanced,listing only,listing options={style=rk},
  frame hidden,boxrule=0pt,sharp corners,colback=paper,
  borderline west={1.5pt}{0pt}{klblue},
  left=19pt,right=4pt,top=2pt,bottom=2pt,boxsep=1pt,
  width=0.74\linewidth,center,before skip=3pt,after skip=2pt}

\newtheorem{thm}{Theorem}

\tcbset{statement/.style={enhanced,breakable,frame hidden,boxrule=0pt,sharp corners,
  colback=paper,borderline west={1.5pt}{0pt}{black!42},
  left=7pt,right=6pt,top=3pt,bottom=3pt,before skip=7pt plus 2pt,after skip=7pt plus 2pt}}
\tcolorboxenvironment{thm}{statement}
\tcolorboxenvironment{prop}{statement}
\crefname{equation}{Eq.}{Eqs.}
\Crefname{equation}{Equation}{Equations}
\crefname{figure}{Fig.}{Figs.}
\Crefname{figure}{Figure}{Figures}
\crefname{section}{Sec.}{Secs.}
\Crefname{section}{Section}{Sections}
\crefname{table}{Tab.}{Tabs.}
\Crefname{table}{Table}{Tables}
\crefname{algorithm}{Alg.}{Algs.}
\Crefname{algorithm}{Algorithm}{Algorithms}
\crefname{thm}{Thm.}{Thms.}
\Crefname{thm}{Theorem}{Theorems}
\crefname{prop}{Prop.}{Props.}
\Crefname{prop}{Proposition}{Propositions}
\crefname{appendix}{App.}{Apps.}
\Crefname{appendix}{Appendix}{Appendices}

\newcommand{\RKtable}{\small\setlength{\tabcolsep}{6pt}\renewcommand{\arraystretch}{1.12}}
\newcommand{\RKlow}{\makebox[2.7em][l]{\textcolor{bigreen!72!black}{\textbf{low}}}}
\newcommand{\RKhigh}{\makebox[2.7em][l]{\textcolor{gateorange!92!black}{\textbf{high}}}}
\newcommand{\RKzero}{\textcolor{bigreen!72!black}{$\mathbf{0}$}}
\newcommand{\RKbest}[1]{\textcolor{bigreen!72!black}{\textbf{#1}}}

\definecolor{linkblue}{HTML}{1F5FB0}
\hypersetup{colorlinks=true,linkcolor=linkblue,citecolor=linkblue,urlcolor=linkblue,
  pdftitle={REINFORCE-K: Stable Asynchronous RL with KL-Regularized Importance Sampling},
  pdfauthor={Jian Hu, Yifan Zhang, Binfeng Xu, Hao Zhang, Linglin Jing, Shaokun Zhang, Yunheng Zou, Huiying Li, Jan Kautz, Yi Dong},
  pdfsubject={NVIDIA Technical Report}}

\title{REINFORCE-K: Stable Asynchronous RL\\with KL-Regularized Importance Sampling}
\author[1]{Jian Hu$^{\dagger}$}
\author[1]{Yifan Zhang}
\author[1]{Binfeng Xu}
\author[1]{Hao Zhang}
\author[1]{Linglin Jing}
\author[1]{Shaokun Zhang}
\author[1]{Yunheng Zou}
\author[1]{Huiying Li}
\author[1]{Jan Kautz}
\author[1]{Yi Dong$^{\dagger}$}
\affil[1]{NVIDIA}
\AddToHook{cmd/maketitle/after}{%
  \begingroup
  \footnotetext[2]{Contact: \href{mailto:jianh@nvidia.com}{jianh@nvidia.com},
    \href{mailto:yidong@nvidia.com}{yidong@nvidia.com}.}%
  \endgroup
}

\begin{document}
\maketitle

\begin{abstract}
Asynchronous reinforcement learning (RL) lets a language model keep learning while its rollouts are still being generated, at the price of a mismatch: the rollout engine and the learner assign different probabilities to the same token, because the engine's weights are older (weight lag) and its numerical kernels differ (kernel mismatch). Common corrections such as masks and clipping buy stability by giving up exactness, while trainer--inference invariance (TII) keeps importance sampling (IS) exact by engineering the kernel mismatch away, which is hard even with a coding agent and leaves weight lag untouched. We propose REINFORCE-K, a much simpler method: it keeps unclipped IS and adds one loss term, a reverse-KL penalty that keeps the learner close to the probabilities the engine recorded, whichever source the mismatch comes from. The penalty targets what makes IS unstable: we prove that, for bounded ratios, it bounds the variance of the importance weights, while the reward update of each token stays unbiased. On long-horizon tool-calling agents in real software environments, a far harder task than reasoning, REINFORCE-K gives the best held-out result on a 35B mixture-of-experts model, and it keeps a weaker, dense 9B model training where a sample mask collapses. In a controlled comparison on a reasoning task, with no kernel engineering, it trains as stably and as accurately as IS with TII where token caps and masks collapse and a sample mask degrades, and it remains stable at larger policy lags.
\end{abstract}
\abscontent

\section{Introduction}
\label{sec:intro}
Asynchronous reinforcement learning (RL) scales the post-training of language models by overlapping generation with policy optimization \citep{espeholt2018impala,noukhovitch2025asyncrlhf,fu2025areal,piche2025pipelinerl,huang2026stable,hu2026flashreinforce}. The overlap matters most for reasoning and tool use, where response lengths vary so much that a synchronous learner leaves hardware idle while it waits for the slowest rollout. Keeping this gain requires learning reliably from rollouts that are already out of date.

\begin{figure}[!htb]
\centering
\includegraphics[width=0.62\linewidth]{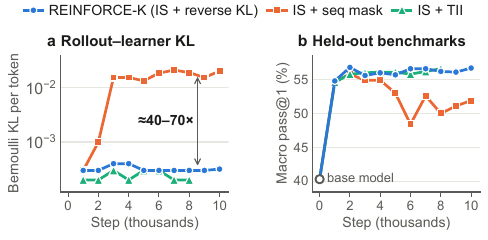}
\caption{\textbf{A reverse-KL penalty does the work of trainer--inference invariance (TII).} Reasoning task: all three runs use unclipped importance sampling at policy lag 2. \textbf{(a)}~Rollout--learner KL (\cref{sec:setup}) on the trained tokens. The penalty keeps it close to the level reached under TII; under a sample mask (seq mask) it grows to \numLagTwoRatioMin--\numLagTwoRatioMax$\times$ that under the penalty. \textbf{(b)}~Accuracy on five held-out benchmarks. The penalty matches TII; the seq mask falls behind. Step 0 is the base model.}
\label{fig:headline}
\end{figure}

The difficulty is that asynchronous rollouts are not on-policy. By the time a rollout is trained on, the learner has moved on, and the rollout engine and the learner assign different probabilities to the same token. There are two reasons \citep{hu2026reinforcezero}. The first is \emph{weight lag}: the engine generated the rollout with older weights. The second is \emph{kernel mismatch}: the engine and the trainer compute the same network with different low-level GPU kernels, the routines behind matrix multiplication, attention and normalization, and their floating-point results differ even when the weights are identical \citep{yao2025mismatch,he2025nondeterminism}. Either way, the learner is asked to improve one policy with data from another, and if nothing corrects for the difference, training collapses \citep{liu2025seqmis}.

Most corrections limit what a mismatched sample may contribute. PPO \citep{schulman2017ppo} and GRPO \citep{shao2024deepseekmath} clip the probability ratio, later methods mask tokens or drop whole responses on which the two policies disagree too much \citep{liu2025seqmis,li2026trustregionmasking,qi2026dppo,hu2026flashreinforce}, and score centering \citep{marek2026sc} subtracts the mean score, the mean gradient of the log-probability, in place of reweighting. These rules are simple and they stabilize training, at the price of some exactness. Each equals the true gradient when there is no mismatch and approximates it otherwise (\cref{sec:diagnosis}). A token mask leaves a drift that moves probability regardless of which tokens earned the reward. A sample mask trains the learner only on the responses that stayed close to it, a selected subset. Score centering averages over the tokens the engine produced, while the policy gradient averages over those the learner would produce. None of these rules acts on the mismatch itself: a cap or a mask steps in once a ratio is already extreme, and none pulls the two policies back together.

Importance sampling (IS) is the correction that is exact at every token: it reweights a token by the ratio $w$ of its probability under the learner to its probability under the engine. Its weakness is variance. When the two disagree, a few tokens receive large weights and dominate a batch, and training becomes unstable although each token's update is right on average. Kernel mismatch is a main source of such weights, which is why REINFORCE Zero \citep{hu2026reinforcezero} enforces \emph{trainer--inference invariance} (TII): engine and learner are made to compute identical probabilities at identical parameters, and unclipped IS then trains stably. TII has two limits. It is hard to build, even with a coding agent: the two systems are matched kernel by kernel and then tuned again for performance. And it removes only kernel mismatch. Weight lag is left to IS, and nothing limits it as rollouts age.

This paper shows that stable unclipped IS does not need matched kernels: a much simpler remedy does the work of TII. IS becomes unstable when the ratio $w$ strays far from one, so we keep IS as it is and penalize the ratio for straying. \RK adds to unclipped IS one term: a penalty on the reverse KL divergence $\KL(\pi_\theta\,\|\,\mu)$ of the learner $\pi_\theta$ from the rollout policy $\mu$, estimated on the sampled tokens from the log-probabilities that IS already uses (\cref{sec:method}; ten lines of code, \cref{alg:rk}). This is the right quantity to control: we prove that, for ratios within a band around one, the variance of the IS weights is within a constant factor of the penalty (\cref{thm:variance}), so a small penalty means a small variance. Score centering reaches a low variance by dropping the IS weights and accepts a bias; \RK keeps them, and with them a reward update that is unbiased at every token (\cref{tab:corrections}). And because the penalty acts on the measured ratio, it does not need to know whether a mismatch comes from weight lag or from kernels.

We test it first where a correction matters most (\cref{sec:experiments}): long-horizon tool-calling agents in real software environments, in episodes of up to 65k tokens. On a 35B mixture-of-experts model \RK gives the best held-out result. On a weaker, dense 9B model, whose training on this task is unstable, a sample mask collapses and score centering stalls, while \RK trains for the whole run. In a controlled comparison on a reasoning task, on standard kernels, that is, without TII, IS alone lets the mismatch run away, a token cap and a token mask collapse within two thousand steps, and a sample mask slowly loses both stability and accuracy. \RK keeps the mismatch close to the level reached under TII and matches its accuracy (\cref{fig:headline}); it gets there sooner than score centering. At larger policy lags it keeps the mismatch small, with or without TII. The contribution is simplicity (ten lines, one coefficient, no extra forward pass) and the theory behind it.

\section{Background}
\label{sec:setting}
\paragraph{Asynchronous rollouts.}
A policy $\pi_\theta(a_t\mid h_t)$ emits a token $a_t$ given the history $h_t$ (the prompt, the earlier tokens, and any tool output), and a finished response $\tau$ receives a reward $R(\tau)$. The goal is to maximize $J(\theta)=\E_{\tau\sim\pi_\theta}[R(\tau)]$. Rollout engines hold weight snapshots, refreshed from time to time, and keep generating while the learner updates. Each token is stored with its probability $\mu(a_t\mid h_t)$ under the engine's \emph{rollout policy} $\mu$. The \emph{importance ratio} of a token is
\begin{equation}
 w_t(\theta)=\frac{\pi_\theta(a_t\mid h_t)}{\mu(a_t\mid h_t)},
 \label{eq:ratio}
\end{equation}
the ratio that PPO and GRPO clip, here with the probability the engine recorded as its denominator. \emph{Policy lag} is the number of learner steps between the weights that wrote a token and the weights being updated.

\paragraph{Two sources of mismatch.}
Let $\theta_k$ be the learner's weights and $\theta_v$ the older weights of the rollout. Write $\pi_{\theta_v}$ for the old weights evaluated by the learner and $\mu_v$ for the same weights evaluated by the engine. Then \citep{hu2026reinforcezero}
\begin{equation}
 \log w=\log\frac{\pi_{\theta_k}}{\mu_v}
 =\underbrace{\log\frac{\pi_{\theta_k}}{\pi_{\theta_v}}}_{\text{weight lag}}
 +\underbrace{\log\frac{\pi_{\theta_v}}{\mu_v}}_{\text{kernel mismatch}}.
 \label{eq:decomposition}
\end{equation}
Weight lag typically grows with the policy lag and with the step size, and vanishes when the two sets of weights are synchronized. Kernel mismatch is present even at lag zero; TII removes it by making both systems return the same token probabilities at identical weights and histories. We call kernels \emph{standard} when each system runs its default implementation.

\paragraph{The target update.}
Fix one history $h$. Let $p=\pi_\theta(\cdot\mid h)$ be the learner's next-token distribution and $q=\mu(\cdot\mid h)$ the rollout policy's, with common support, so that $w=p/q$. Let $s(a)=\nabla_\theta\log p(a)$ be the \emph{score} of a token, the direction in parameter space that makes it more likely, and $A(a)$ its advantage: the expected reward when $a$ is chosen at this history and the rollout policy writes the rest, minus a baseline that depends only on the prompt. The advantage is held fixed in differentiation. REINFORCE \citep{williams1992reinforce} multiplies the two and averages over the learner's own tokens:
\begin{equation}
 g^\star=\E_p[A\,s]=\Cov_p(A,s).
 \label{eq:target}
\end{equation}
The second form holds because the score averages to zero under the learner, $\E_p[s]=0$; for the same reason a baseline leaves the update unchanged. We call $g^\star$ the \emph{per-token target} and measure bias against it. Every correction in this paper, like PPO and GRPO, takes the histories as the rollouts wrote them and corrects a token given its history. Without mismatch, the per-token targets of a rollout add up, in expectation, to the gradient of $J$. With mismatch they add up to the gradient of a token-level objective, which approximates $J$ to first order \citep{zheng2025stabilizing}, with a gap that trust-region analysis bounds in terms of the KL divergence between the rollout policy and the learner \citep{kakade2002cpi,schulman2015trpo}.

\paragraph{Importance sampling.}
\label{sec:is}
A rollout gives us tokens drawn from the engine's $q$, not from the learner's $p$. Weighting each token by the importance ratio $w$ switches from one to the other exactly: since $q\,w=p$, $\E_q[wf]=\E_p[f]$ for any $f$, and taking $f=As$, $s$ and $1$ gives
\begin{equation}
 \E_q[w\,A\,s]=g^\star,\qquad\E_q[w\,s]=0,\qquad\E_q[w]=1.
 \label{eq:is}
\end{equation}
Unclipped IS therefore recovers $g^\star$ in expectation at any mismatch, and a baseline stays harmless. Its cost is variance, since a token that the engine sampled rarely but that the learner now favors receives a large weight, and one such token can dominate a batch. The variance of the weights is itself a divergence between the two policies,
\begin{equation}
 \mathrm{Var}_q(w)=\E_q\bigl[(w-1)^2\bigr]=\chi^2(p\,\|\,q),
 \label{eq:second-moment}
\end{equation}
which is zero only when $p=q$ and has no upper limit. One rare token is enough to make it large: with $p=(0.9,0.1)$ and $q=(0.99,0.01)$, the second token has weight 10 and supplies 0.81 of a variance of 0.82. REINFORCE Zero shows in a Gaussian model that this variance can by itself destabilize training: a step size that converges without mismatch diverges with it.

\section{REINFORCE-K}
\label{sec:method}
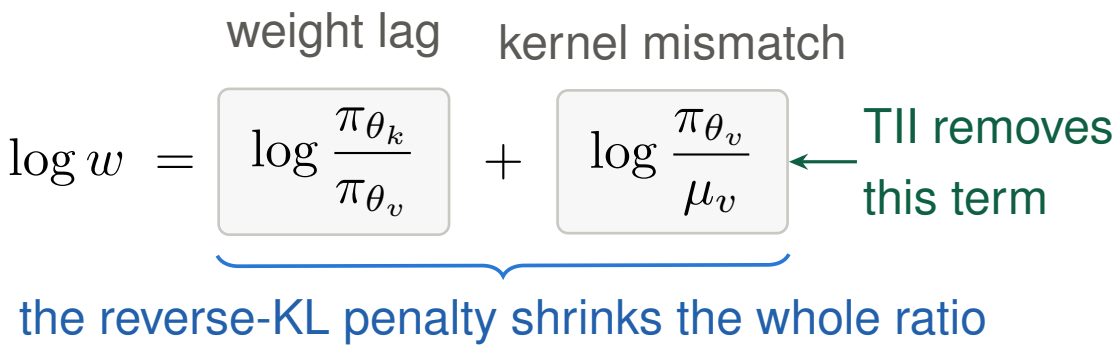
\begin{figure}[!htb]
\centering
\begin{tikzpicture}[font=\sffamily\small,>={Stealth[length=3.6pt,width=3pt]}]
\tikzset{term/.style={draw=rulegray,line width=0.5pt,rounded corners=2pt,fill=paper,
  inner xsep=6pt,inner ysep=3.5pt,minimum height=9mm}}
\node[term] (lag) at (0,0) {$\displaystyle\log\frac{\pi_{\theta_k}}{\pi_{\theta_v}}$};
\node[term,right=7mm of lag] (ker) {$\displaystyle\log\frac{\pi_{\theta_v}}{\mu_v}$};
\node[left=1mm of lag,inner sep=1pt] {$\log w\;=$};
\node at ($(lag.east)!0.5!(ker.west)$) {$+$};
\node[above=0.6mm of lag,text=ink2] {weight lag};
\node[above=0.6mm of ker,text=ink2] {kernel mismatch};
\node[right=4.5mm of ker,text=bigreen!55!black,align=left,inner sep=1pt] (al) {TII removes\\this term};
\draw[->,draw=bigreen!55!black,line width=0.6pt] (al.west) -- (ker.east);
\draw[decorate,decoration={brace,mirror,amplitude=4pt},draw=klblue,line width=0.7pt]
  ($(lag.south west)+(0,-1.3mm)$) -- ($(ker.south east)+(0,-1.3mm)$)
  node[midway,below=4.5pt,text=klblue!80!black,align=center] {the reverse-KL penalty shrinks the whole ratio};
\end{tikzpicture}
\caption{\textbf{One penalty covers both sources of mismatch.} TII removes one. The reverse-KL penalty acts on the measured ratio, and therefore on both.}
\label{fig:where}
\end{figure}

Existing corrections change the estimator or remove one source of the mismatch (\cref{sec:diagnosis}). \RK keeps unclipped IS, the estimator that is unbiased at every token, and penalizes what makes it unstable: how far the ratio $w$ strays from one (\cref{fig:where}).

\subsection{Objective}
The loss adds to unclipped IS a penalty on the reverse KL divergence of the learner from the rollout policy. \RK minimizes
\begin{equation}
 \mathcal L(\theta)=-\,\E_\mu\Bigl[\underbrace{\bar w}_{\text{IS}}\Bigl(\underbrace{A\,\log\pi_\theta}_{\text{REINFORCE}}
 -\underbrace{\tfrac{\beta}{2}(\log w)^2}_{\text{reverse-KL penalty}}\Bigr)\Bigr],
 \label{eq:objective}
\end{equation}
where $\bar w$ is the ratio $w$ held fixed in differentiation, $A$ is the advantage of \cref{sec:setting}, $\beta$ sets the strength of the penalty, and the expectation averages over the tokens of the rollouts (\cref{eq:loss}). The weight corrects both terms, since the reverse KL, $\E_{\pi_\theta}[\log w]$, also averages over the learner's tokens. The reference $\mu$ is the engine that wrote the batch, not a fixed model: it moves forward each time the engines receive new weights. The penalty therefore limits how far the learner runs ahead of its rollouts, not how far it travels over training.

\paragraph{Estimating the reverse KL.}
Computed exactly, the reverse KL needs a sum over the vocabulary and the engine's full next-token distribution. The penalty of \cref{eq:objective} needs only the sampled tokens and the log-probabilities IS already uses, and its gradient is exactly that of the reverse KL, $\E_\mu[w\,(\log w)\,s]=\nabla_\theta\KL(\pi_\theta\,\|\,\mu)$. In practice we found it more stable to set this IS weight to one (\cref{eq:loss}), which changes the gradient only at second order in $\log w$:
\begin{equation}
 \KL(\pi_\theta\,\|\,\mu)\;\approx\;\E_\mu\bigl[\tfrac12(\log w)^2\bigr],
 \label{eq:estimators}
\end{equation}
which holds up to terms of third order in $\log w$ \citep{schulman2020klapprox}; to this order the KL is the same in both directions. Unweighted, the gradient $(\log w)\,s$ grows only logarithmically in the ratio, while that of a variance penalty $(w-1)^2$ grows as $w^2$: the penalty adds no large weights of its own.

\paragraph{Implementation.}
In a PPO or GRPO trainer such as verl \citep{sheng2024hybridflow}, \RK is a small change: remove the ratio clip, as in REINFORCE Zero, and add one term (\cref{alg:rk}). It needs no mismatch mask, no reference model, no extra forward pass and no kernel port: both terms use log-probabilities that the trainer already has. For each prompt we sample $G$ responses and give every token of response $i$ the group-mean advantage $A_i=R_i-G^{-1}\sum_{j\in\mathcal G(i)}R_j$ \citep{liu2025drgrpo}, where $\mathcal G(i)$ holds the responses to the same prompt. For a batch of $B$ responses with $T_i$ tokens each, the loss is
\begin{equation}
 \widehat{\mathcal L}=-\sum_{i,t}\frac{\bar w_{it}\,A_i}{B\,T_i}\log\pi_{it}+\frac{\beta}{N}\sum_{i,t}\tfrac12(\log w_{it})^2,
 \label{eq:loss}
\end{equation}
where $\pi_{it}=\pi_\theta(a_{it}\mid h_{it})$ and $N=\sum_iT_i$ is the token count. The first term has the gradient of the usual policy loss (\texttt{seq-mean-token-mean}) without the clip; the penalty is a \texttt{token-mean}. Each token contributes
\begin{equation}
 \Bigl(\frac{A_i\,w_{it}}{B\,T_i}-\frac{\beta}{N}\log w_{it}\Bigr)\,\nabla_\theta\log\pi_\theta(a_{it}\mid h_{it})
 \label{eq:grad}
\end{equation}
to the update direction: its \emph{reward update}, the usual IS-weighted advantage, minus a pull proportional to how far its log-probability has moved from the engine's, with the same coefficient for every token of the batch.

\begin{algorithm}[!htb]
\caption{The \RK loss in PyTorch}
\label{alg:rk}
\begin{rkcode}
def rk_loss(logp, logq, adv, mask, beta=1e-3):
    # logp, logq: [B, T] learner / engine log-probs
    # adv:        [B, 1] reward minus group mean
    # mask:       [B, T] 1 on tokens, 0 on padding
    log_w = (logp - logq).masked_fill(mask == 0, 0.0)
    pg = -adv * log_w.exp().detach() * logp * mask  # IS
    kl = 0.5 * log_w ** 2              # reverse KL
    pg = (pg.sum(1) / mask.sum(1)).mean()  # seq mean
    kl = kl.sum() / mask.sum()             # token mean
    return pg + beta * kl
\end{rkcode}
\end{algorithm}

\subsection{The Penalty Bounds the Variance of IS}
\label{sec:why}
Unclipped IS has no bias (\cref{eq:is}); its instability comes from the variance of its weights, $\mathrm{Var}_q(w)=\E_q[(w-1)^2]$ (\cref{eq:second-moment}). At a history, the KL estimate of \cref{eq:estimators} is half of
\begin{equation}
 \varepsilon^2=\E_q\bigl[(\log w)^2\bigr].
 \label{eq:eps}
\end{equation}
The two expressions differ only in $w-1$ against $\log w$, and these agree when the ratio is close to one, so the penalty measures the variance of the weights. With $p=(0.5,0.5)$ and $q=(0.6,0.4)$, for example, $\varepsilon^2=0.040$ and $\mathrm{Var}_q(w)=0.042$. \Cref{thm:variance} makes this precise.
\begin{thm}[The penalty bounds the variance of IS]
\label{thm:variance}
Suppose the ratio of every token at a history lies in the band $[e^{-c},e^{c}]$ for some $c>0$, and let $\kappa(x)=(e^x-1)/x$. Then
\begin{equation}
 \kappa(-c)^2\,\varepsilon^2\;\le\;\mathrm{Var}_q(w)\;\le\;\kappa(c)^2\,\varepsilon^2.
 \label{eq:variance-bound}
\end{equation}
If moreover $|A|\le A_{\max}$ and $\|s\|\le s_{\max}$, the IS update $w\,A\,s$, whose mean is $g^\star$ (\cref{eq:is}), has variance $\mathrm{Var}_q(w\,A\,s)=\E_q\|w\,A\,s-g^\star\|^2$, which satisfies
\begin{align}
 \mathrm{Var}_q(w\,A\,s)&=\E_p\bigl[w\,\|A\,s\|^2\bigr]-\|g^\star\|^2\notag\\
 &\le A_{\max}^2s_{\max}^2\,\bigl(1+\kappa(c)^2\varepsilon^2\bigr).
 \label{eq:second-moment-bound}
\end{align}
\end{thm}
On every token $w-1$ equals $\log w$ times a factor between $\kappa(-c)$ and $\kappa(c)$ (proof in \cref{app:kl-proof}). The constants of \cref{eq:variance-bound} tend to one as $c\to0$, and for ratios between $\tfrac12$ and $2$ they are 0.52 and 2.08. Step 3 of the proof also bounds the variance by the KL our runs record, the mean of $-\log w$: if no ratio exceeds $e^c$, then $\mathrm{Var}_q(w)\le\psi(c)\,\KL(q\,\|\,p)$ with $\psi(c)=(e^c-1)^2/(e^c-1-c)$. In the \RK run of \cref{fig:collapse}a this approximate KL is near $5\eminus4$: on average (\cref{app:table}), the variance bound of the IS update is within $0.2\%$ of the on-policy one for ratios up to 2, and within $6\%$ up to 100, while IS alone, whose KL nothing limits, allows $100$ times (\cref{tab:corrections}).

First, the equality in \cref{eq:second-moment-bound} shows where the variance of the IS update comes from: its second moment is that of on-policy REINFORCE with every token counted once more by its ratio, so the variance is at most $1+\mathrm{Var}_q(w)$ times the on-policy bound $A_{\max}^2s_{\max}^2$. Second, within the band $\mathrm{Var}_q(w)$ is the penalty up to a constant factor, in both directions, so a small penalty keeps $1+\mathrm{Var}_q(w)$ near one. Third, the penalty makes leaving the band rare: whatever the other ratios, the tokens with $w\le e^{c}$ add at most $\kappa(c)^2\varepsilon^2$ to $\mathrm{Var}_q(w)$, and the engine samples a token outside the band with probability at most $\varepsilon^2/c^2$.

\section{Relation to Existing Corrections}
\label{sec:diagnosis}
Every correction is a way of getting from an average over the engine's $q$ to an average over the learner's $p$. We read each by the bias and the variance of its reward update for a single token at one history, against the per-token target $g^\star$ (\cref{tab:corrections}). None of them corrects the distribution of the histories, so the sequence-level gap between the token-level objective and $J$ (\cref{sec:setting}) remains for all of them; it is bounded in terms of the divergence that \RK penalizes. A cap, a mask and score centering reach a low variance and accept a bias; unclipped IS has no bias and a variance that nothing limits; TII removes one source of that variance, the kernel term; \RK keeps IS unbiased and penalizes what drives its variance (\cref{thm:variance}).

\begin{table}[!htb]
\caption{\textbf{Bias and variance of each correction for a single token at one history}, where the biases can be compared term by term. Every row, score centering included, leaves out the sequence-level bias from the distribution of histories (\cref{sec:diagnosis}). \emph{Bias}: the expected reward update minus the per-token target $g^\star$ (\cref{eq:target}). \emph{Variance}: against $V_0=A_{\max}^2s_{\max}^2$, the on-policy bound. $C$: the largest weight a cap or a token mask leaves; $\E_M$: the mean over the responses a sample mask keeps. The last three rows share one reward update, of variance at most $(1+\chi^2(p\,\|\,q))\,V_0$: under IS, $1+\chi^2=\E_p[w]\le\max w$, which nothing limits; under \RK, $\chi^2\le\psi(c)\,\KL(q\,\|\,p)$ for weights up to $e^c$ (\cref{sec:why}): on average in our main run (\cref{sec:exp-gate}, \cref{app:table}), $1.002\,V_0$ for weights up to 2, $1.06\,V_0$ up to 100.}
\label{tab:corrections}
\centering
\RKtable\fontsize{9}{11}\selectfont\renewcommand{\arraystretch}{1.05}
\resizebox{\linewidth}{!}{%
\begin{tabular}{@{}lll@{}}
\toprule
\textbf{Correction} & \textbf{Bias} & \textbf{Variance}\\
\midrule
Token cap (TIS) & $-\E_p[(1-m)\,A\,s]$,\quad$m=\min(1,C/w)$ & \RKlow$\le C\,V_0=2\,V_0$\\
Token mask (IcePop) & $-\E_p[(1-m)\,A\,s]$,\quad$m\in\{0,1\}$ & \RKlow$\le C\,V_0=5\,V_0$\\
Sample mask (FlashREINFORCE) & $\E_M[w\,A\,s]-g^\star$ & \RKlow high-mismatch responses dropped\\
Score centering & $\Cov_q(A,s)-\Cov_p(A,s)$ & \RKlow$\le1\,V_0$\\
\midrule
Unclipped IS & \RKzero & \RKhigh$\le(1+\chi^2)\,V_0$, with no upper limit:\\[-1.8pt]
 & & \hspace{2.7em}$100\,V_0$ when the largest weight is 100\\
IS + TII & \RKzero & \RKlow at a small lag (e.g., 8)\\[-1.8pt]
 & & \RKhigh at a very large lag (e.g., 1024)\\
\midrule
\textbf{\RK (ours)} & \RKzero & \RKlow$\le(1+\psi(c)\,\KL)\,V_0$; in our main run:\\[-1.8pt]
 & & \hspace{2.7em}$1.06\,V_0$ when the largest weight is 100\\
\bottomrule
\end{tabular}}
\end{table}

\subsection{Masks and Clipping Limit the Weights}
\label{sec:masks}
Masks and clipping start from the IS estimator of \cref{eq:is} and limit its weights. A cap, as in truncated IS (TIS) \citep{yao2025mismatch}, limits the ratio to a constant $C$. A \emph{token mask} drops the tokens whose ratio or divergence has moved too far \citep{ling2025icepop,qi2026dppo}; the clip of PPO and GRPO \citep{schulman2017ppo,shao2024deepseekmath} acts as a one-sided one, since a token gets no gradient once its ratio leaves the clip range in the direction its advantage favors. A \emph{sample mask}, or sequence mask (seq mask), drops whole responses \citep{liu2025seqmis,li2026trustregionmasking}, as does FlashREINFORCE \citep{hu2026flashreinforce}. Each multiplies the weight by a factor $m$ between 0 and 1, held fixed in differentiation: $m=\min(1,C/w)$ for a cap and $m\in\{0,1\}$ for a mask. With the factor set token by token, \cref{eq:is} becomes
\begin{align}
 \E_q[m\,w\,A\,s]&=\E_p[m\,A\,s]\notag\\
 &=\Cov_p(A,ms)+\underbrace{\E_p[A]\,\E_p[ms]}_{\text{score drift}},
 \label{eq:mask}
\end{align}
which is $g^\star$ when nothing is capped or dropped ($m\equiv1$).

\textbf{A token mask adds a score drift.} The second term is new: a masked score need not average to zero. For a mask that keeps a set $S$ of tokens, $\E_p[ms]=\sum_{a\in S}\nabla_\theta p(a)=\nabla_\theta\,p_\theta(S)$, so this term pushes probability into or out of the kept set as a whole, in proportion to the average advantage $\E_p[A]$, whether or not the individual tokens were good. Centering the advantage across responses does not remove this term, because the average advantage \emph{at a given history} need not be zero: a prefix that tends to succeed has a positive one.

\textbf{A sample mask shifts the sample distribution.} It leaves the IS update of each kept response as it is and changes which are kept: IS assumes data from the engine's distribution, but the learner trains only on responses that passed the mask, those on which it has moved least.

\subsection{Score Centering Uses No Weights}
\label{sec:sc}
Score centering \citep{marek2026sc} drops the weights, so none can explode; confidence-dependent corrections \citep{yu2026rethinking} are another alternative to reweighting. Without any correction, the update on rollout tokens is $\E_q[A\,s]=\Cov_q(A,s)+\E_q[A]\,\E_q[s]$ \citep{hu2026reinforcezero}. Under $q$ the score no longer averages to zero, which adds a drift. Subtracting the mean score removes it:
\begin{align}
 g_{\rm SC}&=\E_q\bigl[A\,(s-\E_q[s])\bigr]=\Cov_q(A,s)\notag\\
 &=g^\star+\sum_a(q-p)(a)\,\bigl(A(a)-\E_q[A]\bigr)\,s(a).
 \label{eq:sc}
\end{align}
The second line uses $\E_p[s]=0$ to write $g^\star=\E_p\bigl[(A-\E_q[A])\,s\bigr]$. The last term remains because the covariance is taken over the tokens the engine produced, not over those the learner would produce. It is zero when $p=q$ and of first order in the mismatch otherwise. Score centering is an additive correction: subtracting the mean score keeps the on-policy variance bound, but cannot turn an average under $q$ into one under $p$. IS is multiplicative: weighting by the ratio does exactly that, but its variance grows with the ratios, which \RK penalizes.

\subsection{TII Removes One of Two Sources}
\label{sec:tic}
REINFORCE Zero \citep{hu2026reinforcezero} enforces TII and thereby sets the kernel term of \cref{eq:decomposition} to zero: with batch-invariant kernels \citep{he2025nondeterminism} and a matched forward pass, engine and learner return the same probabilities at the same weights. Related work reduces the mismatch with FP16 arithmetic \citep{qi2025fp16} or uses a zero-mismatch reference as a diagnostic \citep{zhong2026tim}. With TII, unclipped IS trains stably. It is a principled fix, and it has two limits.

\textbf{It is an engineering project.} Attention, normalization, matrix multiplication and expert routing each have to be ported, verified and tuned for performance in both systems, and again whenever the architecture or the engine changes. For the 35B model, a coding agent (Claude Fable~5) needs one to two days of tuning on two DGX~H100 systems. Matched kernels also run slower: REINFORCE Zero reports steps $6.8\%$ longer and rollout throughput $8.7$--$12.5\%$ lower.

\textbf{Weight lag is left to IS.} IS handles a moderate lag, but as rollouts age or updates grow, so does the variance of its weights (\cref{eq:second-moment}).

\subsection{Earlier KL Penalties}
\label{sec:related-kl}
The form of our loss goes back to the early 2000s: the surrogate \citep{kakade2002cpi}, whose gradient is REINFORCE with importance weights \citep{peshkin2002scarce}, and KL trust regions and penalties as in TRPO and PPO \citep{kakade2001npg,schulman2015trpo,schulman2017ppo,zhang2026rpg}. The problem does not: here an engine and a learner disagree even at identical weights. What matters is where the KL is anchored and what it is paired with. PPO's KL-penalized variant resembles our loss in form only (\cref{app:ppo}). PPO takes several minibatch updates per batch; its KL, from the policy before them, starts at zero and is their trust region. \RK takes one; its KL, from the probabilities the engine recorded, starts above zero and serves only to contain the mismatch. A rollout--learner KL penalty on sampled tokens is used with score centering \citep{zhang2026sfckl}. New here are a simple solution to this problem and the theory behind it: with unclipped IS and this penalty alone, training on standard kernels matches IS with TII, and for bounded ratios the penalty bounds the variance of the weights (\cref{thm:variance}).

\section{Experiments}
\label{sec:experiments}
\subsection{Setup}
\label{sec:setup}
We run two tasks, with rollouts from vLLM engines \citep{kwon2023vllm}. The agent task trains Qwen3.5-35B-A3B, a mixture-of-experts (MoE) model, and Qwen3.5-9B, a weaker dense model \citep{qwen2026qwen35}, as agents in the real software environments of skill2env-lite \citep{skill2envlite2026}. The reasoning task trains DeepSeek-R1-Distill-Qwen-1.5B \citep{deepseekai2025r1} on MATH problems \citep{qi2025fp16,qi2026dppo}, as REINFORCE Zero does \citep{hu2026reinforcezero}; there, three main runs use unclipped IS at policy lag 2 and differ only in what keeps it stable. \mkKL\ \emph{\RK} adds the penalty with $\beta=10^{-3}$. \mkGate\ \emph{IS + seq mask} drops a response whose mismatch exceeds a threshold \citep{hu2026flashreinforce}. \mkBI\ \emph{IS + TII} runs batch-invariant kernels in engine and trainer. Four further runs are baselines: \mkIS\ \emph{IS alone} adds nothing to unclipped IS, \mkTIS\ \emph{TIS} caps the ratio \citep{yao2025mismatch}, \mkIce\ \emph{IcePop} masks tokens whose ratio leaves a fixed range \citep{ling2025icepop}, and \mkSC\ \emph{score centering} (SC) \citep{marek2026sc} drops the ratio and subtracts the engine's mean score, computed over its 32 most likely tokens. All runs except IS + TII use standard kernels. Every run with the penalty uses the same $\beta$, and IS with it stays stable throughout: three models from 1.5B to 35B, two tasks, policy lags from 2 to 64, with and without TII.

Every experiment in this paper uses a deliberately large learning rate: a larger value makes each update move the policy further, as under a larger weight lag, so that training is harder to keep stable. On the reasoning task it is $3\eminus6$, although in our tests $10^{-6}$ gives better accuracy for this model and batch size. We measure the mismatch with two estimates of the divergence $\KL(\mu\,\|\,\pi_\theta)$ on the trained tokens. The \emph{approximate KL} is the mean of $-\log w$; every run logs it. The \emph{rollout--learner KL}, the quantity that the seq mask thresholds, is a Bernoulli lower bound on it, so the main runs are compared on the seq mask's own measure. On the reasoning task we report pass@1 over 16 samples: held-out accuracy averages five math benchmarks, and AIME averages AIME 2025 (one of the five) and AIME 2026. \Cref{app:details} gives the configuration.

\begin{figure}[!htb]
\centering
\includegraphics[width=\linewidth]{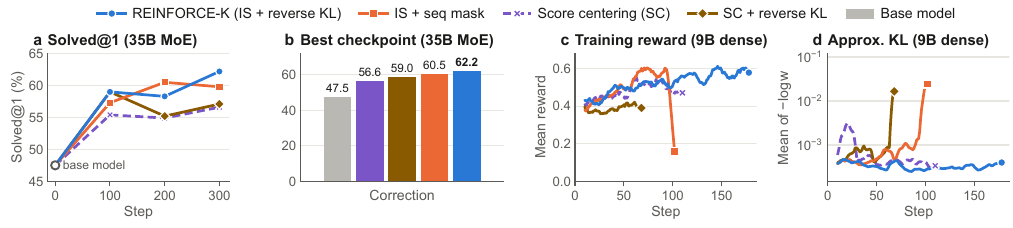}
\caption{\textbf{Tool-calling agents: \RK gives the best held-out result on the 35B model and holds the unstable 9B model} (skill2env-lite). \textbf{(a)}~Solved@1 of Qwen3.5-35B-A3B (MoE) on the held-out tasks of TBLite at steps 100, 200 and 300, from the base model. \textbf{(b)}~The same at each run's best checkpoint. \textbf{(c)}~Training reward and \textbf{(d)}~approximate KL of Qwen3.5-9B (dense), as 10-step means; a marker ends each run.}
\label{fig:agent}
\end{figure}

\subsection{Long-Horizon Tool-Calling Agents}
\label{sec:exp-agent}
\textbf{Setup.} The agent task is a complex, real environment, far harder than the reasoning task. Every task is a container with its own files and programs, in which the agent works for dozens of turns: it runs commands, reads their output and writes code, and one verdict of a verifier at the end rewards every token of the episode. An episode holds up to 65k tokens of context, eight times a response of the reasoning task. For each model four runs differ only in the loss: \emph{\RK}, \emph{IS + seq mask} and \emph{score centering}, as above, and \emph{SC + reverse KL}, which adds the penalty to score centering (\cref{sec:related-kl}). Training is short, a few hundred steps, yet separates the corrections. We evaluate on the held-out tasks of TBLite \citep{openthoughts2026tblite} and report solved@1, the share of attempts that pass every check of the verifier, for the 35B model at steps 100, 200 and 300 and at each run's best checkpoint.

\textbf{\RK gives the best held-out result.} Training the 35B MoE model is stable, and the corrections differ in how far they get (\cref{fig:agent}a, b). The best checkpoint of \RK, at step \numAgentBigBestAt, solves \numAgentBigRK\% of the held-out tasks, \numAgentBigGain{} points above the base model, against \numAgentBigGainGate{} for the seq mask, \numAgentBigGainSCKL{} for SC + reverse KL and \numAgentBigGainSC{} for score centering; the mean verifier reward agrees (\cref{app:details}).

\textbf{A weaker model is unstable, and \RK holds it.} As a complement, the dense 9B model is small for a task this complex, and its training is unstable: runs collapse easily (\cref{fig:agent}c, d). The seq mask pulls ahead for a while and pays for it. Its KL takes off, and its per-step reward falls to zero within ten steps. Score centering stalls: its training reward peaks at \numAgentNineSCPeak{} and falls back to \numAgentNineSCEnd{} by step \numAgentNineSCSteps. With score centering as the reward term, the same penalty keeps the KL low for \numAgentNineSCKLLowSteps{} steps, until it jumps after a single large-gradient update and the run ends; its reward stays near \numAgentNineSCKLReward{}. Here it is the IS term that learns. Under \RK the KL stays flat over the whole run of \numAgentNineRKSteps{} steps, while the training reward rises from \numAgentNineRKFirst{} to a peak of \numAgentNineRKPeak, and its checkpoint of step 100 solves \numAgentNineGain{} points more of the held-out tasks than the base model. Both outcomes repeat: in two further pairs of runs at half the learning rate, with mask thresholds of \numAgentNineRepeatGateA{} and \numAgentNineRepeatGateB{}, the seq mask collapsed again, by steps \numAgentNineRepeatCollapseA{} and \numAgentNineRepeatCollapseB{}, and \RK did not.

\begin{table}[!htb]
\caption{\textbf{Main results on the reasoning task}, each run at its best checkpoint: the saved checkpoint (one per 1,000 steps) with the highest held-out accuracy. The learning rate is deliberately large, to stress stability, and not the best one for accuracy (\cref{sec:setup}). ``KL'': the rollout--learner KL at step \numTabKLAt. ``Steps to reward 0.95'': steps until the mean training reward of the last 100 reaches 0.95. Bold green: the best value of each column. $^{\dagger}$Runs that fail (\cref{sec:exp-gate}) end before step \numTabKLAt{} and list only the approximate KL of their last 200-step window, a measure on which \RK is near 5 (\cref{fig:collapse}a).}
\label{tab:main}
\centering
\RKtable\footnotesize\setlength{\tabcolsep}{3pt}
\resizebox{\linewidth}{!}{%
\begin{tabular}{@{}llccccc@{}}
\toprule
& & \multicolumn{2}{c}{\textbf{Training}} & \multicolumn{3}{c}{\textbf{Best checkpoint} (accuracy in \%)}\\
\cmidrule(lr){3-4}\cmidrule(l){5-7}
\textbf{Method} & \textbf{Kernels} & \textbf{KL} ($\times10^{-4}$) $\downarrow$ & \textbf{Steps to reward 0.95} $\downarrow$ & \textbf{Step} $\downarrow$ & \textbf{Held-out} $\uparrow$ & \textbf{AIME 25/26} $\uparrow$\\
\midrule
\input{data/tab_summary_rows.tex} 
\bottomrule
\end{tabular}}
\end{table}

\begin{figure}[!htb]
\centering
\includegraphics[width=\linewidth]{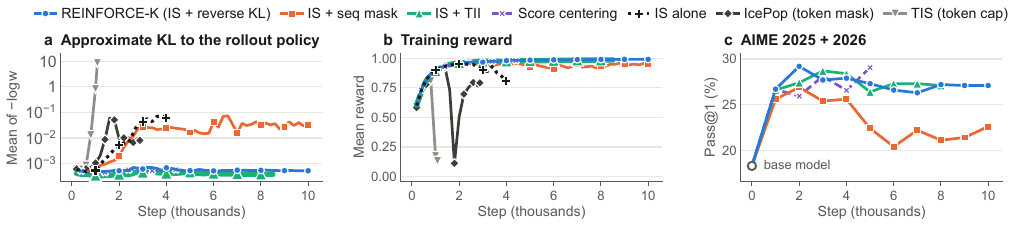}
\caption{\textbf{IS alone, caps and masks lose control of the mismatch; \RK holds it at the level of TII.} \textbf{(a)}~Approximate KL between rollout policy and learner and \textbf{(b)}~training reward, as 200-step means. \textbf{(c)}~AIME 2025 and 2026 at the saved checkpoints. IS alone breaks down and TIS and IcePop collapse as their KL runs away; the seq mask's KL grows after step 2,000 and its accuracy falls; \RK keeps its KL flat, tracks TII and peaks at step \numBestKLAt; score centering is stable but rises more slowly.}
\label{fig:collapse}
\end{figure}

\subsection{Masks Fail; REINFORCE-K Holds}
\label{sec:exp-gate}
The reasoning task adds a controlled, long-run comparison: seven runs of up to \numFinalKLAt{} steps, with TII as a reference.

\textbf{IS alone, a token cap and a token mask fail.} With nothing added to unclipped IS, the approximate KL grows more than a hundredfold after step 1,000 and the reward falls to \numISAloneRewardEnd{}. Under TIS the KL runs away within a thousand steps and the reward collapses at step \numTisCollapseAt; \mbox{IcePop} follows about \numIceLongerApprox{} steps later and recovers only in part (\cref{fig:collapse}).

\textbf{A sample mask loses control.} The seq mask holds for about 2,000 steps. Then its KL grows to \numLagTwoRatioMin--\numLagTwoRatioMax{} times that of \RK (\cref{fig:headline}a) and its accuracy falls: at step \numLastShared{} it is \numGateBelowKLBenchLast{} points below \RK on the held-out benchmarks and \numGateBelowKLAimeLast{} on AIME (\cref{fig:headline}b, \cref{fig:collapse}c).

\textbf{The penalty holds.} With \RK the rollout--learner KL stays at $\numLagTwoDriftKLMin$--$\numLagTwoDriftKLMax\eminus4$ and held-out accuracy at \numNewKLMin--\numNewKLMax\% throughout \numFinalKLAt{} steps of training. The penalty is the one term that pulls the learner back toward its rollouts: IS alone is the same run without it. Large weights are rare as well. The mean weight of a step's roughly $10^6$ tokens exceeds 1.001 in \numHeavyKL{} steps under \RK, against \numHeavyIS{} of IS alone's \numHeavyISSteps{}, and never with TII.

\textbf{\RK converges fastest.} Its training reward reaches 0.95 after \numReachKL{} steps, the fastest on standard kernels and level with TII (\numReachBI); the seq mask needs \numReachGateMorePct\% more steps and score centering \numReachSCMorePct\% more (\cref{tab:main}). Its best checkpoint, the highest in \cref{tab:main}, comes at step \numBestKLAt: by then its accuracy has saturated, and it holds through step \numFinalKLAt{} while that of the seq mask falls (\cref{fig:headline}b). At step \numBestKLAt{} score centering is still at \numSCBenchTwoK\% on the held-out benchmarks and \numSCAimeTwoK\% on AIME, against \numBestKLBench\% and \numBestKLAime\%, and reaches \numBestSCBench\% and \numBestSCAime\% only at step \numBestSCAt{} (\cref{fig:collapse}c). Score centering also needs the engine's 32 most likely tokens, while \RK needs only the sampled one.

\subsection{Larger Policy Lag}
\label{sec:exp-lag}
\begin{figure}[!htb]
\centering
\includegraphics[width=0.62\linewidth]{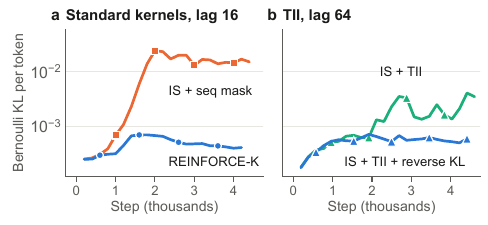}
\caption{\textbf{With a large lag on top of the large learning rate, the penalty keeps the KL stable, with and without TII.} Rollout--learner KL. \textbf{(a)}~Standard kernels at lag 16: the seq mask's KL runs away; the penalty keeps it below $10^{-3}$. \textbf{(b)}~IS + TII at lag 64: the KL drifts after step 2,000; the penalty keeps it flat.}
\label{fig:lag}
\end{figure}

On the same task and on top of the large learning rate, we raise the policy lag in two settings (\cref{fig:lag}). \textbf{Standard kernels, lag 16.} The seq mask's KL takes off earlier than at lag 2 and settles \numLagSixteenWinRatioMin--\numLagSixteenWinRatioMax{} times above that of \RK, which stays below $10^{-3}$ while its training reward keeps rising. \textbf{TII, lag 64.} TII leaves weight lag to IS (\cref{sec:tic}). With engines that receive new weights only every 64 steps, the KL of IS + TII drifts upward: after step 2,000 it is \numLagSixtyFourRatioMin--\numLagSixtyFourRatioMax{} times that of the same run with the penalty, which stays at $\numLagSixtyFourPenMin$--$\numLagSixtyFourPenMax\eminus4$ at no cost in held-out accuracy (\numLagSixtyFourBenchKLMin--\numLagSixtyFourBenchKLMax\% with the penalty, \numLagSixtyFourBenchBIMin--\numLagSixtyFourBenchBIMax\% without). The penalty thus helps IS with TII as well: under a large lag and a large learning rate, it is what keeps the KL stable.

\subsection{REINFORCE-K Matches TII}
\label{sec:exp-tic}
TII is the reference for stable unclipped IS. \RK reaches the same point on standard kernels (\cref{tab:main}, \cref{fig:headline}). At their best checkpoints the held-out accuracy is \numBestKLBench\% against \numBestBIBench\% and AIME \numBestKLAime\% against \numBestBIAime\%, gaps within a run's movement between neighboring checkpoints, and the rollout--learner KL at step \numTabKLAt{} is $\numDriftKLTab\eminus4$ in both runs. Stable unclipped IS therefore does not need matched kernels: one loss term gives the stability and accuracy that TII buys with a kernel port.

\begin{figure}[!htb]
\centering
\includegraphics[width=0.62\linewidth]{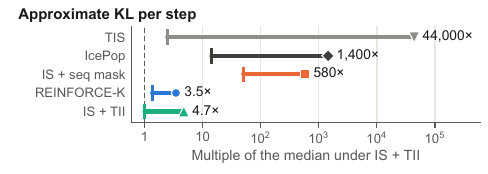}
\caption{\textbf{KL peaks stay as tight as under TII.} Approximate KL per step of the five runs that correct IS, in units of the median under IS + TII. Tick: median over all steps; marker: peak.}
\label{fig:peaks}
\end{figure}

\textbf{KL peaks.} With the penalty, the approximate KL peaks at \numPeakKLOverTIIKL{} times the median under IS + TII, as tight as under TII itself (\numPeakKLOverTIIBI), while the seq mask peaks at \numPeakKLOverTIIGate{} times and IcePop and TIS above a thousand (\cref{fig:peaks}).

\section{Limitations}
\label{sec:limitations}
The penalty is a soft constraint: every step also pulls toward the rollout policy, and too large a coefficient $\beta$ slows learning. With $\beta=10^{-3}$ we saw no such cost on the reasoning task. \RK converges fastest (\cref{tab:main}), and added to IS + TII the penalty costs no held-out accuracy (\cref{sec:exp-lag}). The same value served both tasks and all three models. Adapting $\beta$ during training is left to future work.

\section{Conclusion}
We presented \RK and showed that unclipped importance sampling, REINFORCE and one reverse-KL penalty are enough for stable asynchronous RL. The penalty keeps the learner's token probabilities close to the ones the rollout engine recorded, whether the mismatch comes from weights or from kernels. On long-horizon tool-calling agents, the hardest of our tasks, \RK gives the best held-out result on a 35B model, and it keeps a weaker 9B model training where a sample mask collapses. In a controlled comparison on a reasoning task it matches trainer--inference invariance (TII) on standard kernels where masks collapse or degrade, learns faster than score centering, and keeps the mismatch small at larger policy lags, with or without TII. The whole fix is ten lines of PyTorch (\cref{alg:rk}).

\bibliography{references}
\bibliographystyle{plainnat}

\clearpage
\appendix
\crefalias{section}{appendix}
\crefalias{subsection}{appendix}
\raggedbottom
\section{Proof of \texorpdfstring{Theorem~\ref{thm:variance}}{Theorem 1}}
\label{app:proofs}
\label{app:kl-proof}
We work at one history, with $w=p/q$ and $\varepsilon^2=\E_q[(\log w)^2]$, and assume $|\log w|\le c$ on every token.

\paragraph{Step 1: a function that compares $w-1$ with $\log w$.}
Let $\kappa(x)=(e^x-1)/x$ for $x\ne0$ and $\kappa(0)=1$, so that $e^x-1=\kappa(x)\,x$ for every $x$. Since $\kappa(x)=\int_0^1e^{\lambda x}\,d\lambda$, it is positive and increases with $x$.

\paragraph{Step 2: one token.}
Put $x=\log w$, so that $w-1=e^x-1=\kappa(x)\,x$. As $-c\le x\le c$ and $\kappa$ increases, $\kappa(-c)\le\kappa(x)\le\kappa(c)$, hence
\begin{equation*}
 \kappa(-c)^2(\log w)^2\;\le\;(w-1)^2\;\le\;\kappa(c)^2(\log w)^2.
\end{equation*}

\paragraph{Step 3: average over the tokens.}
The weights average to one, $\E_q[w]=1$, so their variance is $\mathrm{Var}_q(w)=\E_q[(w-1)^2]$. Taking $\E_q$ of the three terms of Step 2 gives \cref{eq:variance-bound}. The right-hand inequality uses only $x\le c$. Likewise $(w-1)^2\le\psi(c)\,(w-1-\log w)$ for $w\le e^c$: the ratio of the two sides, which tends to 2 as $w\to1$, increases with $w$, as its derivative has the sign of $(w-1)\,\phi(w-1)$, where $\phi(z)=2(z-\log(1+z))-z^2/(1+z)$ has $\phi(0)=0$ and $\phi'(z)=z^2/(1+z)^2\ge0$. Taking $\E_q$, with $\E_q[w-1]=0$, gives $\mathrm{Var}_q(w)\le\psi(c)\,\KL(q\,\|\,p)$.

\paragraph{Step 4: the update.}
The IS update $w\,A\,s$ has mean $g^\star$ (\cref{eq:is}), so its variance is $\mathrm{Var}_q(w\,A\,s)=\E_q\|w\,A\,s-g^\star\|^2=\E_q\|w\,A\,s\|^2-\|g^\star\|^2$. Since $q\,w=p$, an average under $q$ that carries one factor $w$ is an average under $p$: $\E_q[w^2f]=\E_p[w\,f]$ for any $f$. With $f=\|A\,s\|^2$ this turns the first term into $\E_p[w\,\|A\,s\|^2]$, which is the equality in \cref{eq:second-moment-bound}. Then $f\le A_{\max}^2s_{\max}^2$ and $\E_p[w]=\E_q[w^2]=1+\mathrm{Var}_q(w)$ give $\E_p[w\,\|A\,s\|^2]\le A_{\max}^2s_{\max}^2\,(1+\mathrm{Var}_q(w))$, Step 3 bounds $\mathrm{Var}_q(w)$ by $\kappa(c)^2\varepsilon^2$, and $-\|g^\star\|^2\le0$ can be dropped. Without mismatch, $w\equiv1$ and the bound is $A_{\max}^2s_{\max}^2$, that of on-policy REINFORCE.\qed

\section{Bias and Variance of Each Correction}
\label{app:table}
This appendix derives the entries of \cref{tab:corrections}, for a single token. At one history the engine draws a token $a\sim q$ and a method applies a reward update $u(a)$. Its \emph{bias} is $\E_q[u]-g^\star$, and its \emph{variance} is the expected squared distance from its mean,
\begin{align}
 \mathrm{Var}_q(u)&=\E_q\bigl\|u-\E_q[u]\bigr\|^2\notag\\
 &=\E_q\|u\|^2-\bigl\|\E_q[u]\bigr\|^2\;\le\;\E_q\|u\|^2.
 \label{eq:var-def}
\end{align}
We use two facts: $q\,w=p$, so that $\E_q[w\,f]=\E_p[f]$ for any $f$; and $\|A\,s\|^2\le V_0=A_{\max}^2s_{\max}^2$ for $|A|\le A_{\max}$ and $\|s\|\le s_{\max}$. On-policy REINFORCE draws $a\sim p$ and applies $A\,s$: it has no bias, and its variance is at most $\E_p\|A\,s\|^2\le V_0$.

\paragraph{Cap and token mask.}
Both replace the weight $w$ by $m\,w$ with $0\le m\le1$ (\cref{sec:masks}). The mean of the update becomes $\E_q[m\,w\,A\,s]=\E_p[m\,A\,s]$, so the bias is $-\E_p[(1-m)\,A\,s]$. If the weights that remain are at most $C$, as under a cap at $C$ (TIS) or a mask that drops every ratio above $C$ (IcePop), then $(m\,w)^2\le C\,m\,w\le C\,w$ and, by \cref{eq:var-def},
\begin{align*}
 \mathrm{Var}_q(m\,w\,A\,s)&\le C\,\E_q\bigl[w\,\|A\,s\|^2\bigr]\\
 &=C\,\E_p\|A\,s\|^2\le C\,V_0.
\end{align*}

\paragraph{Sample mask.}
A sample mask drops the responses whose mismatch, averaged over the response, exceeds a threshold. Most large weights go with them, which lowers the variance of what is kept. The update is then averaged over the kept responses only, $\E_M[w\,A\,s]$: their tokens no longer follow $q$, and their advantages change with them, so this mean is no longer $g^\star$ in general.

\paragraph{Score centering.}
The update is $u=A\,(s-\E_q[s])$. Its mean is $\E_q[A\,s]-\E_q[A]\,\E_q[s]=\Cov_q(A,s)$, while the target is $g^\star=\Cov_p(A,s)$ (\cref{eq:target}): the bias is $\Cov_q(A,s)-\Cov_p(A,s)$, which \cref{eq:sc} writes as a sum over tokens. Its variance is at most $A_{\max}^2\,\E_q\|s-\E_q[s]\|^2\le A_{\max}^2\,\E_q\|s\|^2\le V_0$, the on-policy bound.

\paragraph{Unclipped IS, with or without TII.}
The update is $u=w\,A\,s$. Its mean is $\E_q[w\,A\,s]=g^\star$ (\cref{eq:is}), so it has no bias, and by \cref{eq:var-def} its variance is
\begin{align*}
 \mathrm{Var}_q(u)&=\E_p\bigl[w\,\|A\,s\|^2\bigr]-\|g^\star\|^2\\
 &\le\E_p[w]\,V_0=\bigl(1+\chi^2(p\,\|\,q)\bigr)\,V_0,
\end{align*}
because $\E_q[w^2f]=\E_p[w\,f]$ and $\E_p[w]=\E_q[w^2]=1+\chi^2(p\,\|\,q)$ (\cref{eq:second-moment}). The variance has no upper limit: $\|g^\star\|^2$ does not depend on $q$, and a token $a$ with $A(a)\,s(a)\ne0$ alone adds $p(a)^2\,\|A(a)\,s(a)\|^2/q(a)$ to the first term, which grows without bound as $q(a)\to0$ with $p$ fixed. Since $1+\chi^2=\E_p[w]$ is the mean weight under the learner, it is at most the largest weight, the counterpart of $C$ under a cap: when the largest weight is 100 the bound is at most $100\,V_0$. TII removes the kernel term of the ratio (\cref{eq:decomposition}) and leaves the weight lag as the only mismatch, so the variance is low at a small policy lag and high at a very large one.

\paragraph{\RK.}
The reward update of \RK is that of unclipped IS: it has no bias and a variance of at most $(1+\chi^2)\,V_0$. If no weight exceeds $e^c$, then $\chi^2(p\,\|\,q)=\mathrm{Var}_q(w)\le\psi(c)\,\KL(q\,\|\,p)$ (\cref{app:kl-proof}), so the variance is at most $(1+\psi(c)\,\KL(q\,\|\,p))\,V_0$. With the approximate KL of our main run, $5.3\eminus4$, this is at most $1.002\,V_0$ for weights up to 2 ($\psi=3.26$) and $1.06\,V_0$ for weights up to 100 ($\psi=104$). The bound is linear in the KL, so with the same cap at every history it also holds on average over a batch.

\clearpage
\section{Experimental Details}
\label{app:details}
\paragraph{Notes on the comparison.}
\Cref{tab:setup} lists the configuration. In \cref{tab:main}, AIME is the score of the checkpoint chosen by held-out accuracy, so AIME 2026 has no part in the choice; \cref{fig:headline}b and \cref{fig:collapse}c show the main runs at every saved checkpoint.

\paragraph{Rollout--learner KL.}
For a sampled token with engine probability $\mu_t=\mu(a_t\mid h_t)$ and learner probability $\pi_t=\pi_\theta(a_t\mid h_t)$, the Bernoulli KL \citep{qi2026dppo} is $d_{\rm Bern}(\mu_t,\pi_t)=\mu_t\log\tfrac{\mu_t}{\pi_t}+(1-\mu_t)\log\tfrac{1-\mu_t}{1-\pi_t}$. The rollout--learner KL is its mean over the tokens of each response, then over responses. Reducing a next-token distribution to the two outcomes \{sampled token, any other token\} can only lower a KL divergence, so it is a lower bound on the per-token divergence $\KL(\mu\,\|\,\pi_\theta)$. The seq mask thresholds the per-response mean of the same quantity. \Cref{tab:main} and \cref{fig:headline} report the mean over the 500 steps before each checkpoint; \cref{fig:lag} shows means over consecutive windows of about 200 steps.

\paragraph{Score centering.}
Score centering uses the loss of \citet{marek2026sc} without an importance ratio, $-A_i\bigl(\log p(a_t)-\sum_{a\in H}\gamma_a\log p(a)\bigr)$ with $\gamma_a=q(a)-\rho\,p(a)$ held fixed in differentiation: $H$ holds the engine's 32 most likely tokens, and $\rho=(1-\sum_Hq)/(1-\sum_Hp)$ models the rest of the engine's distribution as the learner's, rescaled.

\paragraph{Tool-calling agents.}
We train on the 1,496 tasks of skill2env-lite that have a built image, with a context limit of 65,536 tokens. The agent runs inside the sandbox of its task, without network access; an episode of the 35B model has 40 to 60 turns. Each step uses 16 prompts with 8 rollouts each, with two batches in flight (policy lag 2); $\beta$ and the mask threshold are those of the main runs. Qwen3.5-9B is trained with a peak learning rate of $2\eminus6$ and up to 16,384 new tokens per turn, and Qwen3.5-35B-A3B with $10^{-6}$ and 8,192. Evaluation uses 83 tasks of TBLite with five attempts each; solved@1 is the share of attempts that pass every check of the verifier, averaged over the tasks. On the 35B model the mean verifier reward gives the same order: \numAgentBigRewBase{} (base model), \numAgentBigRewSC{} (score centering), \numAgentBigRewSCKL{} (SC + reverse KL), \numAgentBigRewGate{} (seq mask) and \numAgentBigRewRK{} (\RK), at the best checkpoints (steps \numAgentBigSCBestAt, \numAgentBigSCKLBestAt, \numAgentBigGateBestAt{} and \numAgentBigBestAt). On the 9B model the step-100 checkpoint of \RK raises solved@1 from \numAgentNineBase\% to \numAgentNineRK\%; the 9B baselines were stopped once their reward had stalled or collapsed (\cref{fig:agent}c).

\paragraph{Numerical check.}
The identities of \cref{sec:masks} and the bounds of \cref{thm:variance} were also checked on random examples; the scripts are part of the supplementary material.

\begin{table}[H]
\caption{\textbf{Training and evaluation configuration.} The first block is shared by the three main runs; the last block lists each run's kernels and correction.}
\label{tab:setup}
\centering\small
\begin{tabular}{@{}l>{\raggedright\arraybackslash}p{0.82\linewidth}@{}}
\toprule
Model & DeepSeek-R1-Distill-Qwen-1.5B\\
Training data & \texttt{sail/Sanity-Test-R1D-1.5B}: 1,460 MATH problems\\
Batch & 32 prompts $\times$ 8 responses $=$ 256 rollouts; one optimizer step per batch\\
Optimizer & AdamW, peak learning rate $3\eminus6$ (deliberately large, to make training less stable; $10^{-6}$ gives better accuracy in our tests), cosine decay to $3\eminus7$, weight decay 0.01\\
Sampling & Temperature 1.0, up to 8,192 new tokens\\
Advantage & Reward minus the mean reward of the responses to the same prompt\\
Loss reduction & Reward term: mean over the tokens of each response, then over the responses; reverse-KL penalty: mean over all tokens of the batch\\
Importance ratio & Exact and unclipped, against the log-probabilities the engine returned with the rollout\\
Policy lag & Number of rollout batches kept in flight: 2 or 16. At lag 64 the pool is that of lag 2 and the engines receive new weights every 64 steps\\
\midrule
Evaluation & MATH-500, AMC23, OlympiadBench, Minerva, AIME 2025 \citep{hendrycks2021math,he2024olympiadbench,lewkowycz2022minerva} (1,516 problems) and AIME 2026, on the weights saved every 1,000 steps: pass@1 over 16 samples, temperature 0.6, top-$p$ 0.95, the training prompt and 8,192 new tokens. Held-out accuracy is the macro average over the first five; AIME is the mean of AIME 2025 and 2026\\
\midrule
\RK & Standard kernels; reverse-KL penalty, estimated by $\tfrac{\beta}{2}(\log w)^2$ on every sampled token, $\beta=10^{-3}$\\
IS + seq mask & Standard kernels; a response is dropped from the reward loss when its rollout--learner KL exceeds 0.05\\
IS + TII & vLLM in batch-invariant mode with matching trainer kernels; no extra loss term (at lag 64 also run with the penalty of \RK)\\
IS alone & Standard kernels; unclipped IS with no cap, no mask and no penalty\\
TIS & Standard kernels; the importance ratio is capped at 2; no ratio clip, no seq mask, no penalty\\
IcePop & Standard kernels; a token is masked when its ratio leaves $[0.5,5]$; no ratio clip, no seq mask, no penalty\\
Score centering & Standard kernels; the loss above in place of the IS term; no seq mask, no penalty\\
\bottomrule
\end{tabular}
\end{table}

\section{Relation to PPO's KL Penalty}
\label{app:ppo}
The loss of \RK resembles PPO's KL-penalized objective \citep{schulman2017ppo}, which goes back to TRPO \citep{schulman2015trpo} and further: the surrogate is from \citet{kakade2002cpi}, its gradient is importance-weighted REINFORCE \citep{peshkin2002scarce}, and the KL trust region stems from the natural policy gradient \citep{kakade2001npg}. What matters is where the KL is anchored and what it is paired with. PPO's KL is measured from the policy before the updates on a batch: it starts at zero and is their trust region. Ours is measured from the probabilities the rollout engine recorded: it starts above zero and serves to contain the mismatch. It is paired with unclipped IS and one update per batch, and for bounded ratios it bounds the variance of the weights (\cref{thm:variance}).

The context matters even where the form is similar. PPO was written for a setting where the sampling policy is the one being updated, and the subtle mismatch between engine and learner did not arise. There its KL penalty performed worse than its clip. In asynchronous RL the result reverses: caps and masks, of which the clip is a one-sided case (\cref{sec:masks}), collapse or degrade, while the KL penalty matches TII on standard kernels (\cref{tab:main}).
\end{document}

%% file: data/numbers.tex
\newcommand{\numLagTwoDriftKLMin}{3}
\newcommand{\numLagTwoDriftKLMax}{4}

\newcommand{\numLagTwoRatioMin}{40}
\newcommand{\numLagTwoRatioMax}{70}

\newcommand{\numTisCollapseAt}{821}

\newcommand{\numIceLongerApprox}{750}

\newcommand{\numLagSixteenWinRatioMin}{25}
\newcommand{\numLagSixteenWinRatioMax}{40}
\newcommand{\numLagSixtyFourRatioMin}{2}
\newcommand{\numLagSixtyFourRatioMax}{7}
\newcommand{\numLagSixtyFourPenMin}{5}
\newcommand{\numLagSixtyFourPenMax}{7}
\newcommand{\numLagSixtyFourBenchBIMin}{55.4}
\newcommand{\numLagSixtyFourBenchBIMax}{56.5}
\newcommand{\numLagSixtyFourBenchKLMin}{55.8}
\newcommand{\numLagSixtyFourBenchKLMax}{56.9}

\newcommand{\numLastShared}{8,000}

\newcommand{\numGateBelowKLBenchLast}{6.2}
\newcommand{\numGateBelowKLAimeLast}{6.1}

\newcommand{\numNewKLMin}{54.8}
\newcommand{\numNewKLMax}{56.8}

\newcommand{\numReachKL}{1,524}

\newcommand{\numReachBI}{1,529}

\newcommand{\numReachSCMorePct}{22}
\newcommand{\numReachGateMorePct}{17}

\newcommand{\numSCBenchTwoK}{53.9}

\newcommand{\numSCAimeTwoK}{25.9}

\newcommand{\numBestKLAt}{2,000}
\newcommand{\numBestKLBench}{56.8}
\newcommand{\numBestKLAime}{29.2}
\newcommand{\numDriftKLTab}{3}

\newcommand{\numBestBIBench}{56.6}
\newcommand{\numBestBIAime}{27.1}

\newcommand{\numBestSCAt}{5,000}
\newcommand{\numBestSCBench}{56.2}
\newcommand{\numBestSCAime}{29.1}

\newcommand{\numTabKLAt}{5,000}
\newcommand{\numFinalKLAt}{10,000}

\newcommand{\numISAloneRewardEnd}{0.80}

\newcommand{\numAgentNineBase}{33.0}

\newcommand{\numAgentNineRK}{38.6}

\newcommand{\numAgentBigRewBase}{0.512}
\newcommand{\numAgentBigRK}{62.2}
\newcommand{\numAgentBigRewRK}{0.666}

\newcommand{\numAgentBigRewGate}{0.651}

\newcommand{\numAgentBigRewSC}{0.609}

\newcommand{\numAgentBigRewSCKL}{0.632}

\newcommand{\numAgentNineGain}{5.6}

\newcommand{\numAgentBigGain}{14.7}
\newcommand{\numAgentBigGainGate}{13.0}
\newcommand{\numAgentBigGainSC}{9.1}
\newcommand{\numAgentBigGainSCKL}{11.5}
\newcommand{\numAgentBigSCKLBestAt}{100}
\newcommand{\numAgentBigBestAt}{300}
\newcommand{\numAgentBigGateBestAt}{200}
\newcommand{\numAgentBigSCBestAt}{300}

\newcommand{\numPeakKLOverTIIGate}{580}
\newcommand{\numPeakKLOverTIIBI}{4.7}
\newcommand{\numPeakKLOverTIIKL}{3.5}

\newcommand{\numHeavyKL}{6}
\newcommand{\numHeavyIS}{104}
\newcommand{\numHeavyISSteps}{4,007}
\newcommand{\numAgentNineRKSteps}{178}
\newcommand{\numAgentNineRKFirst}{0.43}
\newcommand{\numAgentNineRKPeak}{0.61}
\newcommand{\numAgentNineSCPeak}{0.55}
\newcommand{\numAgentNineSCEnd}{0.47}
\newcommand{\numAgentNineSCSteps}{110}

\newcommand{\numAgentNineSCKLReward}{0.39}

\newcommand{\numAgentNineSCKLLowSteps}{63}
\newcommand{\numAgentNineRepeatGateA}{0.1}
\newcommand{\numAgentNineRepeatCollapseA}{78}
\newcommand{\numAgentNineRepeatGateB}{0.05}
\newcommand{\numAgentNineRepeatCollapseB}{58}

%% file: data/tab_summary_rows.tex
IS alone (KL runs away after step 1,000) & standard & 617$^{\dagger}$ & -- & -- & -- & -- \\
TIS (collapses at step 821) & standard & 86{,}000$^{\dagger}$ & -- & -- & -- & -- \\
IcePop (collapses at step 1,586) & standard & 98$^{\dagger}$ & -- & -- & -- & -- \\
\addlinespace[2pt]
Score centering & standard & 4 & 1{,}858 & 5{,}000 & 56.2 & 29.1 \\
IS + seq mask & standard & 135 & 1{,}781 & \RKbest{2{,}000} & 55.8 & 26.9 \\
IS + TII (REINFORCE Zero) & TII & \RKbest{3} & 1{,}529 & 8{,}000 & 56.6 & 27.1 \\
\textbf{REINFORCE-K} (IS + reverse KL) & standard & \RKbest{3} & \RKbest{1{,}524} & \RKbest{2{,}000} & \RKbest{56.8} & \RKbest{29.2} \\